\documentclass[times,review,10pt]{elsarticle}

\usepackage{amssymb}
\usepackage{amsmath}
\usepackage{url}
\usepackage{booktabs}
\usepackage{multirow}
\usepackage{graphicx} 
\usepackage{microtype} 
\biboptions{sort&compress} 
\usepackage[hidelinks]{hyperref} 
\usepackage{placeins} 

\journal{Pattern Recognition}

\begin{document}

\begin{frontmatter}



\title{Spatially-Aware Contrastive Representation Learning for Robust LVLM-Based Image Geolocation}


\author[1,3]{Chun Liu}
\ead{liuchun@henu.edu.cn}

\author[2]{Hao Wei}
\ead{104754241400@henu.edu.cn}

\author[1,3]{Zhenxiang Huo}
\ead{hzxcurry@henu.edu.cn}

\author[1,3]{Gaoshuang Huang\corref{cor1}}
\ead{huanggaoshuang123@163.com}
\cortext[cor1]{Corresponding author.}

\author[1,2]{Linlin Zhu}
\ead{llzhu@henu.edu.cn}

\author[1,2]{Tao Xu}
\ead{txu@henu.edu.cn}

\author[4]{Jie Ma}
\ead{1091513035@qq.com}

\affiliation[1]{
	organization={State Key Laboratory of Spatial Datum, Henan University},
	city={Zhengzhou},
	postcode={450046},
	country={China}
}

\affiliation[2]{
	organization={School of Computer and Information Engineering, Henan University},
	city={Zhengzhou},
	postcode={450046},
	country={China}
}

\affiliation[3]{
	organization={College of Remote Sensing and Geoinformatics Engineering, Henan University},
	city={Zhengzhou},
	postcode={450046},
	country={China}
}

\affiliation[4]{
	organization={Henan ZhongGong Design \& Research Group Co. LTD.},
	city={Zhengzhou},
	postcode={451460},
	country={China}
}

\begin{abstract}
Image geolocation aims to infer the geographic location of an image by exploiting visual and semantic cues embedded in the scene. Recent advances in large vision-language models (LVLMs) have enabled generative geolocation through multimodal understanding and textual reasoning. However, existing LVLM-based approaches optimize location predictions solely at the output level, lacking explicit mechanisms to shape latent representations according to the continuous and hierarchical structure of geographic space. This may lead to geographically inconsistent feature distributions, where spatially close locations are not necessarily represented nearby in the latent space. To address this issue, we propose GeoSACRL, a spatially-aware contrastive representation learning framework that aligns LVLM latent representations with real-world geography for image geolocation. GeoSACRL integrates two key components: a geographic contrastive learning module and a topology-aware GRPO optimization strategy. The former explicitly structures LVLM representations by introducing distance-aware soft supervision and reward-aware representation weighting, encouraging the latent space to preserve real-world geographic relationships. The latter further optimizes structured localization outputs via a composite reward function that integrates format consistency, administrative hierarchy, and continuous spatial distance feedback, providing coarse-to-fine supervision for geographic prediction. Together, the two components jointly enhance both latent geographic consistency and output-level localization accuracy. Extensive experiments on three benchmarks, including IM2GPS3K, YFCC4K, and MP16-Reason-Test, demonstrate that GeoSACRL consistently outperforms retrieval-free and SFT-based baselines. Further analysis verifies that the learned latent representations exhibit stronger alignment with real-world geographic distances, confirming the effectiveness of explicitly incorporating spatial topology into LVLM-based geolocation. The code will be posted at:\url{https://github.com/littlecattt/GeoSACRL.git}
\end{abstract}


\begin{highlights}
\item GeoSACRL jointly optimizes latent representations and outputs via spatially-aware contrastive learning and GRPO under a composite reward. 

\item Distance-aware soft supervision shapes LVLM latent spaces to preserve continuous geographic relationships. 

\item Composite rewards within GRPO integrating administrative and coordinate signals enable robust coarse-to-fine geographic reasoning.
\end{highlights}


\end{frontmatter}



\section{Introduction}
\label{sec1}
The widespread adoption of smartphones, drones, and social media has generated vast amounts of image data, yet much of it often lacks GNSS metadata. Image geolocation aims to infer the shooting location by mining geographical clues embedded in images~\cite{tang2026robust}, such as architectural styles, road
signs, natural landscapes, vegetation distribution, and climatic environments. As an interdisciplinary problem spanning computer vision, geographic
information systems, and multimodal learning, it provides location perception capabilities for applications such as autonomous driving, robot navigation,
disaster emergency response, and news verification ~\cite{desouza2002vision,mavrogiannis2023core,nahavandi2025comprehensive}. However, real-world image geolocation remains challenging due to the absence of explicit landmarks, visually similar scenes across distinct regions, and pronounced intra-regional visual heterogeneity. From a pattern-recognition perspective, worldwide image geolocation can be viewed as a fine-grained recognition problem with a continuous and hierarchically structured label space, where geographic labels are inherently related through physical distance and administrative structures rather than being independent categories. Therefore, effective representations should not only distinguish different locations but also preserve meaningful similarities among
geographically related samples.

Existing approaches to image geolocation predominantly fall into two categories: classification-based and retrieval-based methods. Classification-based paradigms~\cite{weyand2016planet,muller2018geolocation,pramanick2022where,clark2023where}  partition the Earth’s surface into discrete geographic cells and cast localization as  a multi-class prediction problem; while retrieval-based methods~\cite{yang2021cross,zhu2022transgeo,wang2023fine,cepeda2023geoclip,haas2024pigeon,xia2025fg2,haas2023learning} leverage large-scale geotagged image databases and estimate locations by matching query images against visually similar references. While retrieval-based solutions generally achieve superior fine-grained accuracy, both paradigms usually rely on predefined spatial partitions, external databases, or large-scale annotations. More importantly, these
methods mainly optimize prediction or retrieval objectives and do not explicitly encourage learned representations to preserve the continuous structure of geographic space.

The recent advent of large vision-language models \allowbreak(LVLMs)~\cite{liu2023visual,wang2024qwen2,chen2024internvl,achiam2023gpt4,gemini2023family} has opened up a generative paradigm for image geolocation. Unlike discriminative classifiers or retrieval systems, LVLMs can jointly perceive visual inputs and textual contexts, exploiting rich world knowledge and cross-modal reasoning to analyze diverse geographic cues. Early explorations in this direction adopt strategies such as few-shot prompting~\cite{li2024georeasoner}, retrieval-augmented generation~\cite{jia2024g3}, and supervised fine-tuning (SFT) ~\cite{zhou2024img2loc} to produce both location predictions and textual rationales. Nevertheless, these methods typically optimize using sequence-level cross-entropy loss, which does not explicitly account for the geographic severity of prediction errors. Predictions deviating by a few kilometers and those off by thousands of kilometers may incur nearly identical penalties, limiting the model's ability to distinguish fine-grained spatial discrepancies.

To bridge this gap, recent studies have incorporated reinforcement learning—particularly group relative policy optimization (GRPO)~\cite{li2025recognition}—into image geolocation. While these efforts align model behavior with localization objectives via reward functions, they face inherent limitations in capturing the full complexity of geographic topology. Specifically, distance-aware rewards~\cite{wang2025gre} focus narrowly on minimizing metric errors but often disregard administrative semantics, potentially leading to predictions that are numerically close yet administratively incoherent (e.g., misidentifying a city's country). Conversely, administrative hierarchy rewards~\cite{li2025recognition} enforce semantic consistency but are discrete and non-continuous, failing to distinguish between nuanced spatial discrepancies within the same region. Simply integrating these complementary rewards still constitutes an output-centric optimization strategy, because the rewards primarily evaluate generated predictions without explicitly regularizing the latent representation space. Recent studies on spatially-aware representation learning have demonstrated that semantic objectives alone may fail to preserve task-relevant spatial relationships and that explicit spatial supervision can better organize embedding spaces~\cite{servant2026spirl}. However, existing spatial representation learning mainly focuses on intra-image spatial structures, whereas geolocation requires modeling relationships among geographic locations. Without geographic-aware representation constraints, geographically close locations may remain distant in the latent space, limiting the ability of LVLMs to develop geographically coherent representations.

To address this representation-geography misalignment, we propose GeoSACRL (Geographic Spatially-Aware Contrastive Representation Learning), a framework that explicitly aligns LVLM geolocation at both the representation and output levels. GeoSACRL addresses this discrepancy along two complementary dimensions (Fig~\ref{fig:wide_diagram}). At the representation level, we introduce spatially-aware contrastive representation learning, which treats the pooled hidden representations of LVLM-generated responses as anchors and the hidden representations of ground-truth geographic responses as candidates. Rather than imposing a one-hot contrastive target or treating all non-matching candidates uniformly~\cite{hadsell2006dimensionality}, GeoSACRL constructs a soft geographic supervision distribution from Haversine distances~\cite{haas2023learning}, assigning higher supervision weights to geographically proximate locations and lower similarity to distant ones. This explicitly encourages the response-conditioned latent geometry to preserve real-world geographic proximity relationships. At the output level, we complement this representation-level constraint with GRPO and a composite reward mechanism comprising format consistency, administrative hierarchy alignment, and distance-aware localization feedback. These rewards directly optimize the quality of generated geographic predictions, while the representation-level objective explicitly structures the latent space according to geographic distance relationships. By jointly optimizing these two levels, GeoSACRL improves both localization accuracy and the spatial consistency of LVLM representations.

The main contributions of this work are summarized as follows:

1. We introduce GeoSACRL, a novel framework that jointly optimizes geographic representations and localization outputs by coupling spatially-aware contrastive representation learning with GRPO optimization using a composite reward function.

2. We propose a geographic contrastive learning module, which embeds geographic distance into soft supervision to shape LVLM latent spaces that faithfully preserve the continuous and hierarchical structure of geographic space.

3. We devise a composite reward mechanism within the GRPO optimization strategy that unifies structured formatting, hierarchical administrative consistency, and continuous coordinate supervision, enabling robust coarse-to-fine geographic reasoning.

4. We construct a large-scale image geolocation dataset based on MP16, augmented with multi-level administrative labels and high-precision coordinates, facilitating the evaluation of explainable and spatially-aware geolocation models.

\section{Related Work}
\label{sec2}

\subsection{Image Geolocation}
\label{subsec1}
Image geolocation aims to predict the capture location of a given image and has broad applications in urban analysis, navigation, and geospatial data mining~\cite{desouza2002vision}. Early studies mainly followed classification-based or retrieval-based paradigms. Classification-based methods typically partition geographic space into discrete grids or states and formulate geolocation as a state prediction problem~\cite{weyand2016planet,muller2018geolocation,pramanick2022where,clark2023where,seo2018cplanet,vo2017revisiting}. These methods can be effectively trained on large-scale data; however, their prediction granularity is constrained by predefined spatial partitions, making it difficult to precisely characterize distance relationships in continuous geographic space. Retrieval-based methods, in contrast, rely on geotagged reference image databases and infer locations by matching query images with visually similar samples~\cite{yang2021cross,zhu2022transgeo,wang2023fine,cepeda2023geoclip,xia2025fg2,haas2023learning,jia2025georanker}. Visual place recognition (VPR) represents a specialized retrieval-based formulation that focuses on learning robust image representations for large-scale place matching. For example, GSV-Cities~\cite{ali2022gsv} introduced a large-scale Google Street View benchmark and explored deep metric learning strategies for supervised visual place recognition. However, these methods primarily optimize visual similarity between images and lack explicit modeling of continuous geographic relationships among locations. Consequently, their performance remains dependent on reference database coverage and visual appearance consistency.
\par
With the development of large vision-language models (LVLMs), image geolocation has gradually shifted from traditional classification-based and retrieval-based paradigms toward a generative reasoning paradigm~\cite{jia2024g3,zhou2024img2loc,tan2023promises}. Generative methods leverage LVLMs to comprehensively analyze cues in images, such as architectural styles, road signs, vegetation, climate, textual language, and landform characteristics, and generate structured reasoning processes along with coordinate predictions. Compared with traditional methods, such approaches offer stronger semantic representation capabilities and improved interpretability. However, most existing generative geolocation methods rely on supervised fine-tuning or synthetic reasoning data, making them susceptible to annotation quality, reasoning hallucinations, and data distribution biases. Meanwhile, pure sequence-level supervision is inherently misaligned with the continuous nature of coordinate-level localization errors, which limits the model's fine-grained modeling capability in continuous geographic space.

\subsection{Reinforcement Learning-Based Visual-Spatial Reasoning}
\label{subsec2}
Reinforcement learning has recently been explored to improve the reasoning capability and controllability of LVLM models. GRPO~\cite{shao2024deepseekmath} and its application in DeepSeek-R1~\cite{guo2025deepseekr1} demonstrate the effectiveness of relative policy optimization with verifiable rewards. Following this direction, several works have applied reinforcement learning to multimodal reasoning tasks, including visual question answering and image understanding~\cite{yang2025r1onevision,wang2025vlrethinker}.

For image geolocation, reward design plays an important role in guiding
generative localization models. Distance-aware reward strategies~\cite{wang2025gre} introduce continuous supervision by measuring the
geographic deviation between predicted and ground-truth coordinates, which provides more informative optimization signals than sequence-level objectives. Hierarchical reward methods~\cite{li2025recognition} incorporate geographic semantic structures, such as country, region, and city consistency, to improve the reliability of location predictions. However, distance-based rewards mainly optimize spatial accuracy, while hierarchical rewards focus on semantic consistency and cannot fully capture the continuous property of geographic space.

Different from previous methods that only optimize output-level localization behavior, GeoSACRL further introduces representation-level geographic alignment through spatially-aware contrastive learning. The proposed framework jointly models continuous spatial relationships and geographic semantic structures, enabling LVLMs to generate more geographically consistent predictions.

\subsection{Structured Contrastive and Geospatial Representation Learning}
\label{subsec3}
Contrastive learning has been widely used in visual representation learning, text retrieval, and cross-modal alignment by pulling positive samples closer and separating negative samples~\cite{oord2018representation,chen2020simple, radford2021learning}. InfoNCE~\cite{oord2018representation} is one of the most commonly adopted objectives, while supervised contrastive learning further improves representation discrimination by exploiting semantic labels~\cite{khosla2020supervised}. Beyond uniform pairwise treatment, LM-Metric~\cite{yan2024lm} introduces dynamic pair weighting through policy-gradient optimization together with inter-sample contextual modeling, allowing different sample relationships to contribute adaptively to metric learning. More structured supervision has also been explored through hierarchical multi-granular multi-label contrastive learning~\cite{li2025hierarchical}, where hierarchical label correlations are incorporated into the feature space using fine-grained instance-level and coarse-grained class-level contrastive objectives. These studies suggest that representation learning can benefit from explicitly modeling non-uniform and structured relationships among samples and labels, rather than treating all pairwise relationships or categories uniformly.

Geographic representation learning presents a related but distinct challenge, because the relationships among geographic targets are not only structured but also continuously determined by physical distance. Recent studies have therefore introduced geographic information into contrastive representation learning for image geolocation. GeoCLIP~\cite{cepeda2023geoclip} aligns visual representations with geographic coordinates, while other geospatial representation learning approaches explore image-location or cross-modal geographic alignment~\cite{haas2023learning}. These methods demonstrate the effectiveness of geographic constraints in organizing spatial representations.

However, existing geospatial contrastive methods mainly focus on visual encoders or retrieval-oriented frameworks, where geographic supervision is applied to image-level embeddings. Extending these ideas, GeoSACRL explores geographic representation learning in LVLMs by optimizing response-conditioned representations rather than visual embeddings alone. Furthermore, it introduces distance-aware soft geographic supervision instead of discrete location categories, enabling the learned representation space to better reflect continuous geographic relationships.

\section{Methodology}
\label{sec3}
\subsection{Task Definition}
We formulate image geolocation as a structured text generation problem. Given an input image $I$, the model is required to generate the following structured prediction:
\begin{equation}
	\label{eqn:ex1}
	\hat{y} = \{\hat{c}, \hat{s}, \hat{k}, \hat{\phi}, \hat{\lambda}\}
\end{equation}
where $\hat{c}$, $\hat{s}$, and $\hat{k}$ denote the predicted country, state/province, and city names, respectively, and $(\hat{\phi}, \hat{\lambda}) \in [-90^\circ, 90^\circ] \times [-180^\circ, 180^\circ]$ denotes the predicted geographic coordinates, with $\hat{\phi}$ and $\hat{\lambda}$ corresponding to latitude and longitude, respectively. Unlike classification-based methods that partition the Earth’s surface into discrete grid cells and retrieval-based methods that rely on image retrieval, this paper adopts a structured text generation paradigm. This enables the model to provide hierarchical place names and coordinate predictions within a unified output.

\subsection{Overall Framework}
\begin{figure*}[!t]
	\centering
	\includegraphics[width=\textwidth]{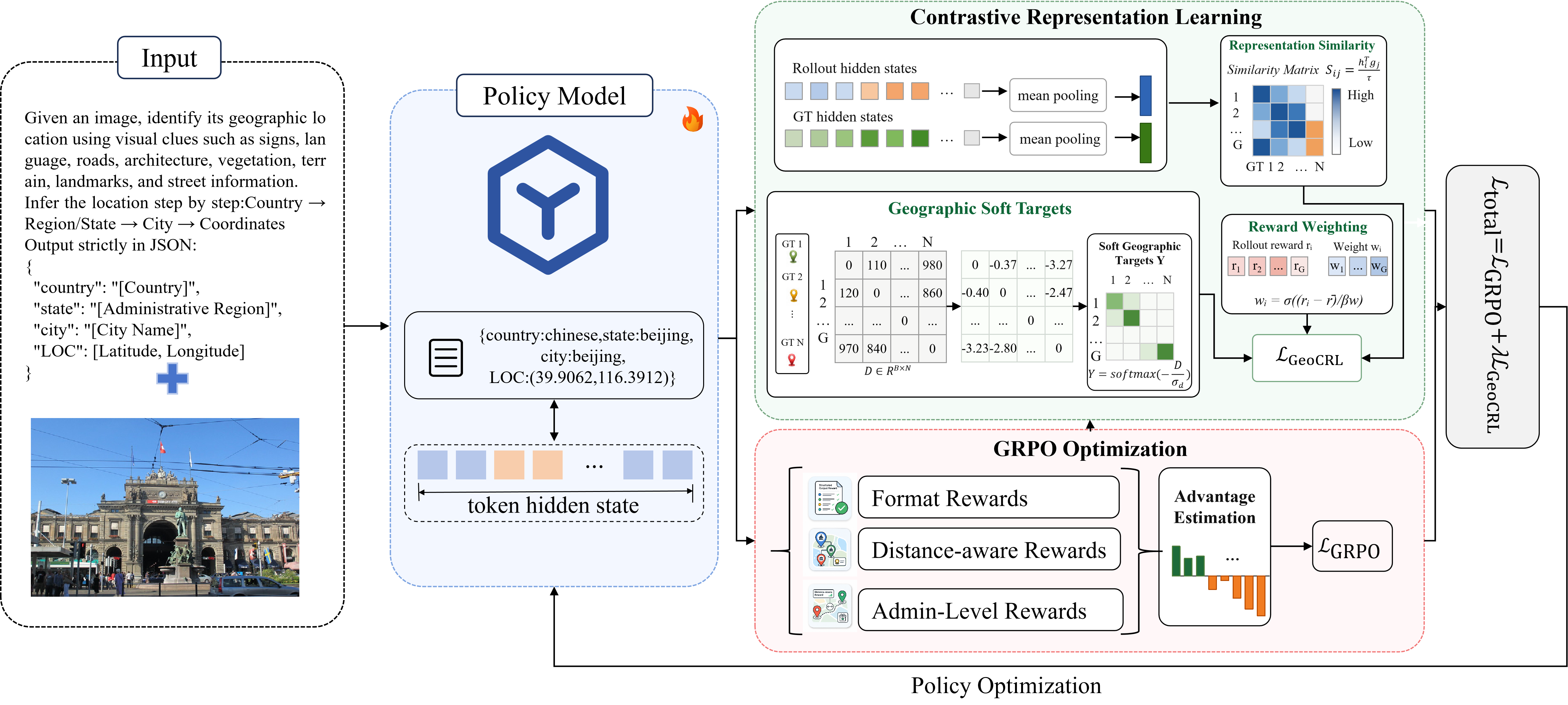}
	\caption{
		Overall training framework of GeoSACRL. Given an input image, the policy model generates multiple rollout responses containing structured geographic predictions. The contrastive representation learning branch first extracts and pools hidden states from rollout and ground-truth responses, and aligns the representation space with geographic topology using Haversine-based geographic soft labels. Meanwhile, the GRPO optimization branch further optimizes the output policy by integrating format, distance-aware, and administrative-level rewards, improving the quality and reliability of generated geographic predictions.
	}
	\label{fig:wide_diagram}
\end{figure*}

To address the challenges of dispersed visual cues, complex geographic hierarchies, and ambiguity among geographically close states in image geolocation, the core idea of this paper is to enhance LVLM spatial awareness by aligning response-conditioned representations with geographic topology, while using distance-aware GRPO to optimize structured localization outputs. Accordingly, we propose the GeoSACRL framework. The overall workflow is illustrated in Fig~\ref{fig:wide_diagram}. Given an input image and a geolocation instruction, the policy model first generates multiple candidate responses, where each rollout output contains structured geographic predictions, including the country, state/province, city, and latitude-longitude coordinates. The training process is jointly optimized through a representation-level SACRL branch and an output-level GRPO branch.

\par The contrastive representation learning branch extracts the hidden representations corresponding to generated responses and ground-truth answers from the LVLMs. Specifically, the last-layer hidden states of the answer completion tokens are aggregated through masked mean pooling to obtain sequence-level geographic representations. The generated response representation is treated as the anchor, while the corresponding ground-truth answer representation serves as the positive candidate and the ground-truth representations from other samples within the batch serve as additional geographic candidates with distance-dependent supervision weights. Different from conventional contrastive learning that assigns identical supervision strength to all negative samples, the proposed method introduces geographic distance-aware weights according to the spatial distances between candidate locations and the ground-truth location. By assigning higher supervision weights to geographically close locations and lower weights to distant locations, the proposed method encourages the latent representation space to preserve the continuous spatial relationships of real geographic space while maintaining discriminative localization capability.

\par The GRPO optimization branch starts from multiple rollouts generated by LVLM and evaluates the quality of each candidate result according to predefined reward functions. Specifically, the model computes a format reward to constrain the structured response template, an administrative hierarchy reward to measure the correctness of administrative division predictions such as country, state/province, and city, and a distance-aware reward based on the Haversine distance between the predicted and ground-truth coordinates. This composite reward design quantifies the quality of generated results along three dimensions: format compliance, semantic hierarchy consistency, and spatial localization accuracy. On this basis, GRPO performs group-wise normalization over the rewards of different rollouts under the same input to obtain relative advantage estimates, and constructs the policy optimization objective by incorporating the probability ratio between the current policy and the reference policy. As a result, while maintaining a valid response format, the model is encouraged to generate geolocation results with consistent administrative hierarchies and smaller coordinate errors.

\subsection{Spatially-Aware Contrastive Representation Learning}

To explicitly align LVLM representations with real-world geographic relationships, we introduce Spatially-Aware Contrastive Representation Learning (SACRL) as the representation-level component of GeoSACRL. Unlike conventional contrastive learning that assumes discrete semantic categories, SACRL models geographic locations as continuous spatial entities and optimizes LVLM response-conditioned representations according to geographic distance. Different from existing geospatial contrastive methods that mainly operate on image-level embeddings, SACRL leverages response representations that incorporate both visual evidence and geographic reasoning information.

Specifically, SACRL aligns generated responses with their corresponding ground-truth geographic representations while assigning distance-aware supervision to candidate locations. Instead of treating all non-target locations as equally negative samples, it constructs soft geographic targets based on geodesic distance, enabling the latent space to preserve continuous spatial relationships. Although response-conditioned representations contain geographic information derived from multimodal reasoning, their similarity may still be affected by lexical and semantic correlations in generated location descriptions rather than actual geographic proximity. SACRL therefore uses ground-truth geographic distances to explicitly regularize these representations toward real-world spatial structures.

\subsubsection{Rollout Representation Construction and Candidate Pool Generation}

During GRPO optimization, the policy model generates multiple rollout responses for each input image. To introduce representation-level supervision, we extract the hidden states from the final transformer layer corresponding to the generated responses.

The hidden states of a batch of rollout responses are denoted as:

\begin{equation}
	\label{eqn:hidden_state}
	H \in \mathbb{R}^{B \times L \times d}
\end{equation}
where \(B\) denotes the number of rollout responses in the current optimization batch, \(L\) denotes the sequence length of each generated response, and \(d\) represents the hidden size of the final Transformer layer. Specifically, each token in the generated response is represented as a \(d\)-dimensional latent vector learned by the LVLM. \(H_{i,t}\in\mathbb{R}^{d}\) denotes the hidden representation of the \(t\)-th token in the \(i\)-th rollout response.

Since each input sequence contains both the geolocation instruction and the generated completion, directly aggregating all hidden states may introduce irrelevant prompt information. Therefore, a completion mask is applied to retain only the tokens corresponding to the generated answer:

\begin{equation}
	\label{eqn:completion_mask}
	M \in \{0,1\}^{B \times L}
\end{equation}
where \(M_{i,t}=1\) indicates that the \(t\)-th token belongs to the generated completion, while \(M_{i,t}=0\) indicates prompt or padding tokens.

The rollout representation is obtained through masked mean pooling followed by L2 normalization:

\begin{equation}
	\label{eqn:rollout_representation}
	z_i =
	\operatorname{Norm}
	\left(
	\frac{
		\sum_{t=1}^{L}M_{i,t}H_{i,t}
	}
	{
		\sum_{t=1}^{L}M_{i,t}
	}
	\right)
	\in \mathbb{R}^{d}
\end{equation}
where \(z_i\) represents the response-conditioned representation containing geographic information encoded by the \(i\)-th rollout response.

To construct representation-level supervision, the corresponding ground-truth answer of each training sample is concatenated with the same geolocation instruction and encoded using the same policy model. Similar to rollout responses, only the hidden states corresponding to the answer completion tokens are retained and aggregated through masked mean pooling:

\begin{equation}
	\label{eqn:gt_representation}
	z_i^{*}\in\mathbb{R}^{d}
\end{equation}
where \(z_i^{*}\) represents the geographic representation of the ground-truth answer.

\subsubsection{Geographic Weight Construction}
Conventional contrastive learning typically assumes a one-hot correspondence between an anchor and its positive candidate. Such supervision is unsuitable for geographic space, where candidate locations exhibit continuous spatial relationships. We therefore construct a soft geographic target distribution directly from ground-truth geodesic distances, allowing nearby locations to retain higher target similarity while progressively reducing the similarity assigned to distant locations.

Based on this observation, we construct geographic distance-aware weights according to the Haversine distance between candidate locations and the ground-truth location:

\begin{equation}
	\label{eqn:geo_weight}
	y_{ij}
	=
	\frac{
		\exp(-d_{ij}/\sigma_{d})
	}
	{
		\sum_{k=1}^{N}
		\exp(-d_{ik}/\sigma_{d})
	}
\end{equation}
where \(y_{ij}\) denotes the geographic supervision weight assigned to the \(j\)-th candidate geographic representation for the \(i\)-th rollout representation. Specifically, \(i\) indexes the rollout representations within the current optimization batch, while \(j\) indexes the candidate geographic representations constructed from the ground-truth answers of samples in the same batch. \(N\) represents the total number of candidate locations in the candidate pool, which is equal to the number of ground-truth geographic representations involved in the current batch.

The term \(d_{ij}\) represents the Haversine distance between the ground-truth location corresponding to the \(i\)-th rollout sample and the location associated with the \(j\)-th candidate geographic representation. Therefore, a smaller \(d_{ij}\) indicates a stronger geographic relationship between the candidate location and the target location, resulting in a larger supervision weight \(y_{ij}\). Conversely, geographically distant candidates receive smaller weights and provide weaker supervision signals.

In our implementation, the geographic distance temperature is set to \(\sigma_{d}=500km\). This distance-aware weighting strategy enables the contrastive objective to model the continuous spatial relationships among candidate locations, allowing the learned representation space to preserve geographic continuity while maintaining fine-grained localization discrimination.

\subsubsection{Distance-Aware Contrastive Optimization}

Based on the geographic distance-aware weighting strategy, the proposed contrastive representation learning objective is formulated as:

\begin{equation}
	\label{eqn:geowcl_loss}
	\mathcal{L}_{\mathrm{CRL}}
	=
	\frac{
		\sum_i
		w_i
		\left[
		-\sum_{j=1}^{N}
		y_{ij}
		\log
		\frac{
			\exp(s_{ij})
		}
		{
			\sum_{k=1}^{N}\exp(s_{ik})
		}
		\right]
	}
	{
		\sum_i w_i
	},
\end{equation}

\begin{equation}
	\label{eqn:similarity}
	s_{ij}
	=
	\frac{
		z_i^{T}z_j^{*}
	}
	{\tau}
\end{equation}
where \(y_{ij}\) represents the geographic supervision weight between the \(i\)-th rollout representation and the \(j\)-th candidate geographic representation, and $s_{ij} $ is the cosine similarity between them. Here, \(i\) ranges over all rollout responses in the current optimization batch, \(j\) ranges over all candidate locations in the candidate pool, and \(N\) denotes the total number of candidate locations participating in contrastive optimization.

To further consider the quality variation among generated responses, we introduce a reward-aware weighting strategy, where the contribution weight of each rollout representation is calculated as \(w_i=\sigma((r_i-\bar r)\beta_{w})\). Here, \(r_i\) denotes the overall reward assigned to the \(i\)-th rollout response by the composite reward function described in Section~\ref{sec:grpo_reward} during GRPO optimization, \(\bar r\) represents the average overall reward within the corresponding rollout group, and \(\beta_{w}\) controls the sharpness of the weighting function. Higher-quality responses with larger overall rewards receive greater weights during representation optimization, whereas lower-quality responses contribute less. This reward-aware weighting mechanism reduces the influence of unreliable rollout responses and prevents noisy constraints from being introduced into the learned representation space.

\subsection{GRPO Optimization}

Within the reinforcement learning framework, the design of the reward function directly determines the direction and efficiency of policy learning. The core challenge of geolocation lies in the fact that prediction errors exhibit clear hierarchy and scale sensitivity: misclassifying Paris as Lyon, which is approximately 400 km away, and misclassifying it as Tokyo, which is approximately 9,750 km away, are fundamentally different in semantics, yet may receive the same binary reward. To address this issue, we adopt a composite reward function that decomposes geographic accuracy into three complementary dimensions: format compliance, administrative hierarchy accuracy, and distance-aware localization precision.

\subsubsection{Format Reward}
The format reward $r_{\mathrm{format}}$ verifies that the response contains non-empty country, state/province, and city fields and a valid coordinate tuple with $\hat{\phi}\in[-90^\circ,90^\circ]$, $\hat{\lambda}\in[-180^\circ,180^\circ]$, excluding the degenerate output $(0,0)$:
\begin{equation}
	\label{eqn:r_format}
	r_{\mathrm{format}} =
	\begin{cases}
		1, & \text{if all required output fields are valid},\\
		0, & \text{otherwise}.
	\end{cases}
\end{equation}
This term mainly stabilizes structured generation and ensures that the remaining rewards can be computed reliably.

\subsubsection{Administrative Hierarchy Reward}
The administrative hierarchy reward is used to evaluate the model’s geographic semantic prediction capability at three levels: country, state/province, and city. Geographic locations naturally exhibit a hierarchical structure: a city belongs to a specific state or province, and a state or province further belongs to a particular country. Therefore, rewarding only the final coordinates cannot sufficiently constrain the model’s intermediate geographic judgments. For example, the model may predict nearby coordinates while providing an incorrect country or city name; alternatively, it may achieve a partial match at the city-name level, while the corresponding country is already incorrect. To address this hierarchical inconsistency, the reward function comprehensively considers prediction results across different administrative levels, with predictions at higher levels serving as prerequisites for scoring at lower levels, thereby encouraging the model to generate more consistent geographic reasoning results.
Let the relaxed string matching function Match(p, g) be defined as:
\begin{equation}
	\label{eqn:match}
	\mathrm{Match}(p,g)=
	\begin{cases}
		1, & p\subseteq g \text{ and } |p|/|g|\geq\theta,\\
		1, & g\subseteq p \text{ and } |g|/|p|\geq\theta,\\
		0, & \text{otherwise},
	\end{cases}
\end{equation}
where $p$ and $g$ are lowercased predicted and ground-truth strings and $\theta=0.7$. The hierarchy-aware score is
The administrative hierarchy reward is formulated as:

\begin{equation}
	\label{eqn:score}
	r_{\mathrm{admin}}
	=
	\lambda_c \mathrm{Match}(\hat{c},c^*)
	+
	\lambda_s r_c\mathrm{Match}(\hat{s},s^*)
	+
	\lambda_k r_cr_s\mathrm{Match}(\hat{k},k^*),
\end{equation}
where \(r_c\), \(r_s\), and \(r_k\) denote the matching indicators for
country, state/province, and city levels, respectively, which are defined as
\(\mathrm{Match}(\hat{c},c^*)\), \(\mathrm{Match}(\hat{s},s^*)\), and
\(\mathrm{Match}(\hat{k},k^*)\). Here, \(c\), \(s\), and \(k\) represent the
corresponding administrative levels. The formulation introduces hierarchical
dependencies among administrative levels, where state-level rewards are
activated only when the country prediction is correct, and city-level rewards
further depend on both country and state-level consistency. The weights \(\lambda_c\), \(\lambda_s\), and \(\lambda_k\) control the contributions of country, state/province, and city consistency, respectively. This coarse-to-fine weighting strategy balances global administrative consistency and fine-grained localization accuracy.

\subsubsection{Distance-Aware Reward}
To compensate for the limitation of the administrative hierarchy reward in modeling continuous geographic relationships, the distance-aware reward further provides continuous spatial feedback based on geographic distances. Although the administrative hierarchy reward evaluates discrete geographic consistency (e.g., country, state/province, and city), it cannot distinguish spatial deviations within the same administrative level. Therefore, this reward function provides continuous supervision according to the geographic distance between predicted and ground-truth locations. Specifically, the great-circle distance \(d\) between the predicted and ground-truth coordinates is calculated using the Haversine formula. Here, \((\hat{\phi},\hat{\lambda})\) denote the predicted latitude and longitude, while \((\phi^*,\lambda^*)\) represent the ground-truth latitude and longitude, respectively. All latitude and longitude values are converted from degrees to radians before applying the trigonometric functions.

\begin{equation}
	\label{eqn:haversine_d}
	\begin{aligned}
		a &= \sin^2\!\left(\frac{\hat{\phi}-\phi^*}{2}\right)
		+\cos(\hat{\phi})\cos(\phi^*)
		\sin^2\!\left(\frac{\hat{\lambda}-\lambda^*}{2}\right),\\
		d &= 2R\,\operatorname{atan2}(\sqrt{a},\sqrt{1-a}),\qquad R=6371\,\mathrm{km},
	\end{aligned}
\end{equation}
with angles converted to radians before evaluation. The distance reward follows task-relevant spatial scales:
\begin{equation}
	\label{eqn:geo_reward}
	r_{\mathrm{geo}}(d)=
	\begin{cases}
		1, & d \leq 0, \\
		1 - 0.02d, & 0 < d \leq 1, \\
		0.98 - 0.18\dfrac{d-1}{24}, & 1 < d \leq 25, \\
		0.80 - 0.30\dfrac{d-25}{175}, & 25 < d \leq 200, \\
		0.50 - 0.25\dfrac{d-200}{550}, & 200 < d \leq 750, \\
		0.25 - 0.15\dfrac{d-750}{1750}, & 750 < d \leq 2500, \\
		0.10 - 0.10\dfrac{d-2500}{17500}, & d > 2500.
	\end{cases}
\end{equation}
The distance thresholds are selected according to common spatial scales in image geolocation tasks, where 1 km, 25 km, 200 km, 750 km, and 2500 km approximately correspond to street-level, city-level, regional-level, country-level, and cross-country localization errors, respectively. This design provides finer-grained supervision for nearby locations while gradually reducing rewards for large spatial deviations. Invalid coordinate predictions, such as out-of-range values or degenerate outputs \((0,0)\), are assigned a penalty of \(r_{\mathrm{geo}}(d)=-0.1\).

\subsubsection{Composite Reward Function}
\label{sec:grpo_reward}
The final rollout reward is
\begin{equation}
	\label{eqn:overall_reward}
	r=w_{\mathrm{format}}r_{\mathrm{format}}+w_{\mathrm{admin}}r_{\mathrm{admin}}+w_{\mathrm{geo}}r_{\mathrm{geo}},
\end{equation}
where $w_{\mathrm{format}}=0.2$, $w_{\mathrm{admin}}=0.3$, and $w_{\mathrm{geo}}=1.0$. This reward branch calibrates the generated output, while SACRL supplies the separate geographic constraint at the representation level.

\subsection{Overall Training Objective}
The overall training objective of GeoSACRL consists of the GRPO policy optimization loss \(\mathcal{L}_{\mathrm{GRPO}}\)  and the contrastive representation learning loss \(\mathcal{L}_{\mathrm{CRL}}\), which is defined as follows:

\begin{equation}
	\label{eqn:total_loss}
	\mathcal{L}_{\mathrm{total}}
	=
	\mathcal{L}_{\mathrm{GRPO}}
	+
	\lambda \mathcal{L}_{\mathrm{CRL}}
\end{equation}

\(\lambda\) is a hyperparameter that balances the contributions of the two loss terms. 

By jointly optimizing the above objective, the model can simultaneously improve its structured generation capability, coordinate prediction accuracy, and the quality of geospatial representations in the latent space.
For each training sample \(x_i\), i.e., the input image and associated metadata, we sample \(G=8\) candidate responses \(\{o_i^{(1)}, \ldots, o_i^{(G)}\}\) from the current policy \(\pi_{\theta}\). After computing the reward value of each response based on the composite reward function, the group-normalized advantage estimate is given by:
\begin{equation}
	\label{eqn:grpo_advantage}
	A_i^{(j)}
	=
	\frac{
		r_i^{(j)}
		-
		\frac{1}{G}\sum_{j=1}^{G} r_i^{(j)}
	}{
		\sqrt{
			\frac{1}{G}\sum_{j=1}^{G}
			\left(
			r_i^{(j)}
			-
			\frac{1}{G}\sum_{j=1}^{G} r_i^{(j)}
			\right)^2
		}
	}
\end{equation}

The policy optimization objective of GRPO is defined as:
{\scriptsize
	\begin{equation}
		\label{eqn:grpo_objective}
		\begin{aligned}
			\mathcal{L}_{\mathrm{GRPO}}(\theta)
			=
			\mathbb{E}_{(x_i,o_i^{(j)})\sim \pi_{\theta_{\mathrm{old}}}}
			\Bigg[
			&\min \Big(
			\rho_i^{(j)} A_i^{(j)},
			\operatorname{clip}
			\left(
			\rho_i^{(j)}, 1-\epsilon, 1+\epsilon
			\right)
			A_i^{(j)}
			\Big) \\
			&-
			\beta D_{\mathrm{KL}}
			\left[
			\pi_{\theta} \Vert \pi_{\mathrm{ref}}
			\right]
			\Bigg]
		\end{aligned}
	\end{equation}
}
where
\begin{equation}
	\label{eqn:importance_ratio}
	\rho_i^{(j)}
	=
	\frac{
		\pi_{\theta}\left(o_i^{(j)} \mid x_i\right)
	}{
		\pi_{\theta_{\mathrm{old}}}\left(o_i^{(j)} \mid x_i\right)
	}
\end{equation}
denotes the likelihood ratio between the current policy and the old policy, \(\epsilon\) is the clipping threshold, \(\beta\) controls the strength of the penalty term, and \(\pi_{\mathrm{ref}}\) denotes the reference policy used to constrain the update. In practice, \(\pi_{\mathrm{ref}}\) is usually instantiated as the previous policy snapshot, serving to regularize the update and ensure training stability.\par
\section{Experiments}
We conduct extensive experiments to validate GeoSACRL's effectiveness on the image geolocation task. The experiments are mainly designed around three questions: first, whether GeoSACRL can improve the LVLM’s geolocation capability without relying on external retrieval; second, whether the proposed method can maintain good generalization ability across evaluation benchmarks with different data distributions and geographic granularities; and third, whether the administrative hierarchy reward, distance-aware reward, and geo-weighted contrastive learning loss each make effective contributions to model performance. To this end, we first introduce the training data, evaluation benchmarks, and evaluation metrics, then present the detailed training settings. We further compare GeoSACRL with existing retrieval-based and retrieval-free methods on datasets including IM2GPS3K, YFCC4K, and MP16-Reason-Test, and finally analyze the impact of each component on model performance through ablation experiments.

\subsection{Experimental Settings}

\subsubsection{Training Dataset Construction}

\begin{figure*}[!t]
	\centering
	
	\includegraphics[width=\textwidth]{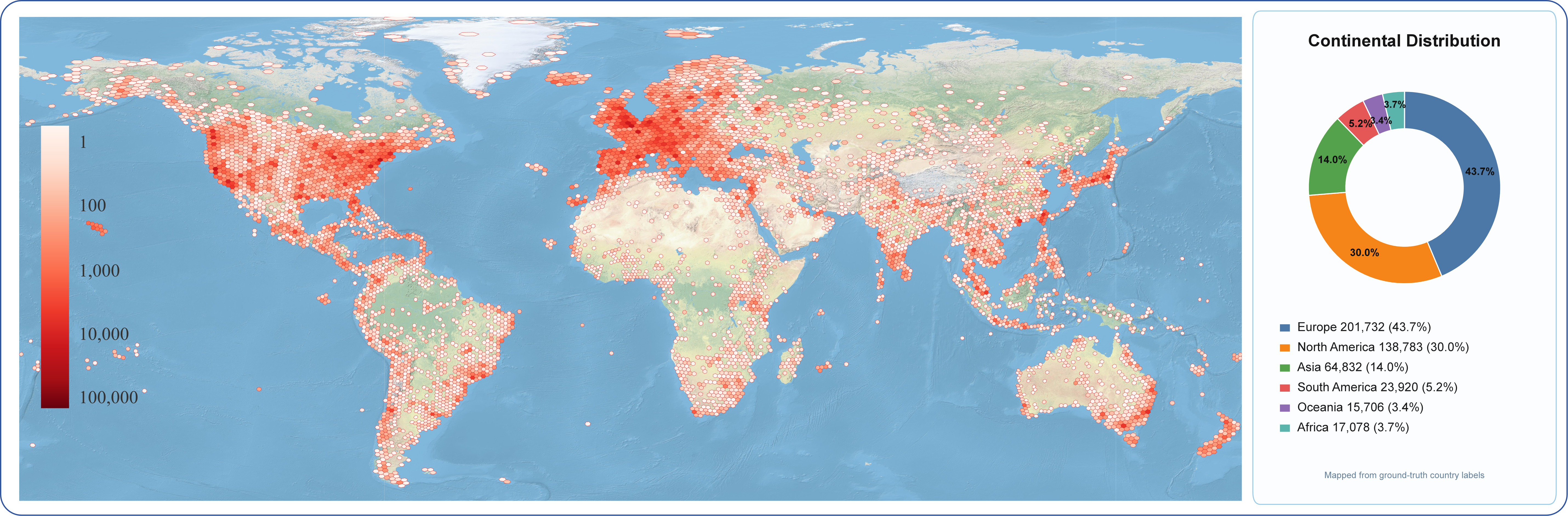}
	\caption{Global spatial and continental distribution of the GeoSACRL dataset. The dataset is filtered and organized based on MP16-Pro with debiased sampling. The world map shows global sample coverage and density, while the donut chart summarizes the continental distribution.}
	\label{fig:wide_diagram2}
\end{figure*}

To enhance the ability of LVLMs to capture global spatial distributions and spatial variations, and to prevent overfitting to visual patterns associated with popular countries, cities, or high-frequency scenes, this paper reselects and reorganizes samples from the MP16-Pro dataset according to their global geographic distribution.
Specifically, we first retain samples with valid latitude-longitude coordinates and complete administrative hierarchy labels, and compute the sample density using regularized geographic grids, as shown in Fig~\ref{fig:wide_diagram2}. To improve the reproducibility of data processing, we perform statistics using fixed grids in the latitude-longitude space and apply capped sampling to spatial cells whose density exceeds a predefined threshold. Meanwhile, samples from low-density states are retained to prevent the training set from being overly concentrated in a small number of popular countries, cities, or tourist landmarks. After filtering, the training set contains approximately 400K samples, covering major continents and diverse urban and natural scenes.To avoid potential evaluation leakage, we further examined potential image-level overlap between the constructed training set and MP16-Reason-Test and confirmed that no duplicate images are shared between the two datasets.

Each sample is organized in the form of an image-instruction-answer triplet. The input part includes a street-view image and a prompt for the geolocation task, while the output part adopts a structured format containing fields for country, state/province, city, and latitude-longitude coordinates. This format not only supports coarse-to-fine hierarchical geographic reasoning, but also facilitates the automatic computation of format rewards, administrative hierarchy rewards, and distance-aware rewards in the subsequent reinforcement learning stage.

\subsubsection{Evaluation Benchmarks}
To evaluate the model’s fine-grained localization capability and global generalization ability, we conduct experiments on three widely used geolocation benchmark datasets: IM2GPS3K, YFCC4K, and MP16-Reason-Test.

The IM2GPS3K dataset, constructed by Hays and Efros, contains 2,997 manually curated Flickr images, each annotated with precise geographic coordinates. This dataset covers various outdoor scenes, including urban streetscapes, landmark buildings, and natural landscapes, and is commonly used to evaluate model performance on fine-grained image geolocation tasks.

The YFCC4K dataset consists of 4,536 geotagged images sampled from the YFCC100M dataset. Compared with IM2GPS3K, YFCC4K provides broader geographic coverage and maintains a relatively balanced distribution across different continents, including diverse visual scenes such as urban, rural, and natural environments. Therefore, this dataset places greater emphasis on evaluating the model’s cross-state generalization ability in globally heterogeneous environments.

MP16-Reason-Test is the test subset of the MP16-Reason dataset proposed by GLOBE, containing 12,000 images covering 145 countries and 3,012 cities. This test set includes indoor, natural, and urban scenes, and is designed to cover a broader geographic range than the training set, including some locations not observed during training. It is therefore suitable for evaluating the model’s ability in reasoning-based geolocation and cross-distribution generalization. 

The detailed statistics of the three datasets are summarized in Table~\ref{tab:datasets}.

\begin{table}[htbp]
	\centering
	\caption{Statistics of different geolocation datasets}
	\label{tab:datasets}
	\resizebox{\columnwidth}{!}{
		\begin{tabular}{lcccc}
			\toprule
			Dataset & Samples & Indoor Scene & Natural Scene & Urban Scene \\
			\midrule
			IM2GPS3K & 2,997 & 545 & 845 & 1,607 \\
			YFCC4K & 4,536 & -- & -- & -- \\
			MP16-Reason-Test & 12,000 & 2,096 & 1,092 & 8,812 \\
			\bottomrule
		\end{tabular}
	}
\end{table}

\subsubsection{Evaluation Metrics}
We follow the evaluation protocol widely adopted in prior image geolocation studies. 
Specifically, for each test sample, we compute the geodesic distance between the model-predicted coordinates and the ground-truth coordinates using the Haversine distance defined in Eq.~\eqref{eqn:haversine_d}. 
Based on this distance, we evaluate the model using Acc@T, which measures the proportion of test samples whose prediction errors are smaller than a given threshold \(T\).

\begin{equation}
	\label{eqn:accuracy_at_threshold}
	\begin{aligned}
		Acc@T = \frac{1}{N} \sum_{i=1}^N I(d_i \leq T)
	\end{aligned}
\end{equation}
where $N$ denotes the number of test samples, $T$ denotes the distance threshold, and $I(\cdot)$ is the indicator function, which takes a value of 1 when the prediction error $d_i$ does not exceed the threshold $T$, and 0 otherwise. The thresholds adopted in this paper include 1 km, 25 km, 200 km, 750 km, and 2500 km, which are used to measure the model's localization capability at the street, city, state, country, and coarse global levels, respectively. A higher accuracy under a given threshold indicates more accurate localization at the corresponding spatial scale. Therefore, this metric can simultaneously reflect the model's fine-grained coordinate prediction capability and coarse-grained spatial judgment capability.

\subsection{Implementation Details}
Our method is built upon Qwen2.5-VL-7B-Instruct and does not rely on an external retrieval module. 
Instead, it enhances the LVLM's geographic reasoning ability through a two-stage training strategy, including supervised fine-tuning and joint reinforcement-contrastive learning.

In the first stage, we perform supervised fine-tuning (SFT)  using all approximately 400K samples. The model is trained with image inputs, geographic reasoning chains, and coordinate annotations, enabling it to generate structured geographic answers that include country, state/province, city, and coordinate information. 
This stage provides the model with basic geolocation knowledge and teaches it to follow the desired output format. It provides a stable initialization for subsequent reinforcement learning and reduces format errors and invalid coordinate outputs during rollout generation.

In the second stage, we jointly optimize the model via GRPO and contrastive representation learning, using approximately 100K selected samples from the training set. For each input image, the policy model generates multiple rollout responses, which are evaluated using a composite reward consisting of the format reward, administrative hierarchy reward, and distance-aware reward. The resulting relative advantages are then used for GRPO policy optimization. Meanwhile, spatially-aware contrastive representation learning extracts the hidden representations of the generated responses and ground-truth answers and constructs geographic supervision weights by normalizing the Haversine-distance-derived similarities over all candidate locations. A reward-aware weighting strategy is further applied to reduce the influence of low-quality rollout responses. This joint optimization encourages the model to generate more accurate structured predictions while learning a continuous and discriminative geographic representation space.

Training is performed using the AdamW optimizer. The learning rate in the supervised fine-tuning stage is set to \(5\times10^{-6}\), the global batch size is 32, and all experiments are conducted on eight Huawei Ascend AI accelerator cards.

\begin{table}[htbp]
	\centering
	\caption{Comparison of geolocation accuracy on the IM2GPS3K and YFCC4K datasets (Acc@T, \%)}
	\label{tab:accuracy_comparison}
	\resizebox{\textwidth}{!}{
		\begin{tabular}{lcccccccccc}
			\toprule
			\multirow{2}{*}{Methods} & \multicolumn{5}{c}{IM2GPS3K} & \multicolumn{5}{c}{YFCC4K} \\
			\cmidrule(lr){2-6} \cmidrule(lr){7-11}
			& 1km & 25km & 200km & 750km & 2500km & 1km & 25km & 200km & 750km & 2500km \\
			\midrule
			\multicolumn{11}{l}{\textit{Retrieval-based Methods}} \\
			{[L]}kNN, $\sigma$ = 4 (ICCV'17) & 7.20 & 19.40 & 26.90 & 38.90 & 55.50 & 2.30 & 5.70 & 11.00 & 23.50 & 42.00 \\
			Img2Loc (SIGIR'24) & 15.34 & 39.83 & 53.59 & 69.70 & 82.78 & 19.78 & 30.71 & 41.40 & 58.11 & 74.07 \\
			PIGEON (CVPR'24) & 11.30 & 36.70 & 53.78 & 72.40 & 85.30 & 10.40 & 23.70 & 40.60 & 62.20 & 77.70 \\
			G3 (NeurIPS'24) & 16.65 & 40.94 & 55.56 & 71.24 & 84.68 & 23.99 & 35.89 & 46.98 & 64.26 & 78.15 \\
			Geo-Ranker (NeurIPS'25) & 18.79 & 45.05 & 61.49 & 76.31 & -- & 32.94 & 43.54 & 54.32 & 69.79 & 82.45 \\
			\midrule
			\multicolumn{11}{l}{\textit{Retrieval-free Methods}} \\
			PlaNet (ECCV'16) & 8.50 & 24.80 & 34.30 & 48.40 & 64.60 & 5.60 & 14.30 & 22.20 & 36.40 & 55.80 \\
			CPLANet (ECCV'18) & 10.20 & 26.50 & 34.60 & 48.60 & 64.60 & 7.90 & 14.80 & 21.90 & 36.40 & 55.50 \\
			ISNs (ECCV'18) & 10.50 & 28.00 & 36.60 & 49.70 & 66.00 & 6.50 & 16.20 & 23.80 & 37.40 & 55.00 \\
			Translocator (ECCV'22) & 11.80 & 31.10 & 46.70 & 58.90 & 80.10 & 8.40 & 18.60 & 27.00 & 41.10 & 60.40 \\
			GeoDecoder (ICCV'23) & 12.80 & 33.50 & 45.90 & 61.00 & 76.10 & \textbf{10.30} & \textbf{24.40} & 33.90 & 50.00 & 68.70 \\
			GeoCLIP (NeurIPS'23) & 14.11 & 34.47 & 50.65 & 69.67 & 83.82 & 9.59 & 19.31 & 32.63 & 55.00 & \textbf{74.69} \\
			GaGA (arxiv'24) & 11.70 & 33.00 & 48.00 & 67.10 & 82.10 & -- & -- & -- & -- & -- \\
			GeoReasoner (ICML'24) & 7.67 & 26.94 & 36.63 & 52.27 & 78.65 & -- & -- & -- & -- & -- \\
			GRE-Suite (NeurIPS'25) & 11.30 & 35.30 & 51.70 & 69.30 & \textbf{85.70} & -- & -- & -- & -- & -- \\
			GLOBE (NeurIPS'25) & 9.84 & 40.18 & 56.19 & 71.45 & 82.38 & -- & -- & -- & -- & -- \\
			\midrule
			Ours & \textbf{16.85} & \textbf{40.71} & \textbf{56.36} & \textbf{73.74} & 85.29 & 8.49 & 20.86 & \textbf{35.71} & \textbf{55.64} & 72.18 \\
			\bottomrule
		\end{tabular}
	}
\end{table}

\begin{table}[!htbp]
	\centering
	\caption{Comparison of geolocation accuracy on the MP16-Reason-Test dataset (Acc@T, \%)}
	\label{tab:mp16_reason_test}
	\resizebox{\linewidth}{!}{%
		\begin{tabular}{lccccc}
			\toprule
			\multirow{2}{*}{Method} & \multicolumn{5}{c}{MP16-Reason-Test} \\
			\cmidrule(lr){2-6}
			& 1km & 25km & 200km & 750km & 2500km \\
			\midrule
			Qwen2.5-VL-7B & 15.42 & 52.72 & 62.86 & 75.11 & 83.47 \\
			InternVL3-8B & 12.01 & 44.17 & 55.66 & 75.36 & 86.98 \\
			Gemma3-27B & 16.03 & 55.63 & 68.07 & 82.59 & 91.29 \\
			Qwen2.5-VL-72B & 17.52 & 59.30 & 71.01 & 84.06 & 91.65 \\
			GPT-4.1 & 20.05 & \textbf{66.76} & \textbf{79.70} & \textbf{89.84} & 94.53 \\
			GeoReasoner-7B & 10.06 & 40.44 & 50.91 & 68.01 & 79.68 \\
			GLOBE-7B (NeurIPS'25) & 17.99 & 62.85 & 73.83 & 86.68 & 92.52 \\
			\midrule
			
			Ours & \textbf{33.35} & 63.33 & 76.64 & 89.07 & \textbf{94.93} \\
			\bottomrule
		\end{tabular}%
	}
\end{table}

\subsection{Experimental Results}

We evaluate the image geolocation performance of GeoSACRL on three datasets: IM2GPS3K, YFCC4K, and MP16-Reason-Test. For comparison, existing methods are divided into retrieval-based and retrieval-free methods. The experimental results are reported in Tables~\ref{tab:accuracy_comparison} and~\ref{tab:mp16_reason_test}.

As shown in Table~\ref{tab:accuracy_comparison}, GeoSACRL performs strongly on IM2GPS3K. Among retrieval-free methods, GeoSACRL obtains the highest accuracies at the 1 km, 25 km, 200 km, and 750 km thresholds, reaching 16.85\%, 40.71\%, 56.36\%, and 73.74\%, respectively. At the 2500 km threshold, it achieves 85.29\%, which is slightly lower than GRE-Suite (85.70\%). These results demonstrate that GeoSACRL provides competitive localization performance across both fine-grained and coarse-grained distance ranges. Compared with retrieval-based methods, GeoSACRL achieves competitive performance without relying on an external geotagged image database. In particular, it outperforms G3 at the 1 km, 200 km, and 750 km thresholds and achieves results comparable to PIGEON at the 2500 km threshold. This indicates that GeoSACRL enables the model to learn effective geographic reasoning and representation capabilities directly from the training data.

On YFCC4K, GeoSACRL achieves accuracies of 8.49\%, 20.86\%, 35.71\%, 55.64\%, and 72.18\% at the five distance thresholds, respectively. Among retrieval-free methods, it achieves the best performance at the 200 km and 750 km thresholds, outperforming GeoCLIP and GeoDecoder. Although its fine-grained performance at the 1 km and 25 km thresholds remains lower than GeoDecoder, and its 2500 km accuracy is lower than GeoCLIP, the results indicate that GeoSACRL maintains competitive  geolocation performance and generalization capability on geographically diverse images.

To further evaluate the geographic reasoning and localization capability of GeoSACRL, we conduct experiments on the MP16-Reason-Test dataset, with the results reported in Table~\ref{tab:mp16_reason_test}. This dataset contains rich geographic hierarchy annotations and diverse localization scenarios, providing a comprehensive evaluation of structured geographic inference. GeoSACRL achieves accuracies of 33.35\%, 63.33\%, 76.64\%, 89.07\%, and 94.93\% at the 1 km, 25 km, 200 km, 750 km, and 2500 km thresholds, respectively. Its 1 km accuracy substantially exceeds GPT-4.1 (20.05\%), GLOBE-7B (17.99\%), and Qwen2.5-VL-72B (17.52\%), demonstrating a clear advantage in fine-grained coordinate prediction. At the 25 km and 200 km thresholds, GeoSACRL outperforms GLOBE-7B and other open-source LVLM baselines, although it remains below GPT-4.1. At the 750 km threshold, its accuracy of 89.07\% is close to that of GPT-4.1 (89.84\%), while its 2500 km accuracy of 94.93\% exceeds GPT-4.1 (94.53\%) and GLOBE-7B (92.52\%).

Overall, the results demonstrate that  GeoSACRL achieves particularly strong performance on IM2GPS3K and MP16-Reason-Test, while maintaining competitive retrieval-free localization capability on YFCC4K.

\FloatBarrier
\subsection{Ablation Analysis}

To investigate the contribution of each component in GeoSACRL, we conduct ablation experiments on the IM2GPS3K benchmark. Specifically, we evaluate the effects of supervised fine-tuning (SFT) initialization, distance-aware reward (DAR), administrative hierarchy reward (AHR), and spatially-aware contrastive representation learning (SACRL). The results are summarized in Table~\ref{tab:ablation_im2gps3k}.

\begin{table}[!htbp]
	\centering
	\caption{Ablation study of GeoSACRL on the IM2GPS3K benchmark.}
	\label{tab:ablation_im2gps3k}
	\resizebox{\textwidth}{!}{
		\begin{tabular}{lccccccccccc}
			\toprule
			\multirow{2}{*}{Method} 
			& \multirow{2}{*}{SFT} 
			& \multicolumn{3}{c}{GRPO Reward Design} 
			& \multicolumn{2}{c}{Contrastive Loss} 
			& \multicolumn{5}{c}{IM2GPS3K} \\
			\cmidrule(lr){3-5} \cmidrule(lr){6-7} \cmidrule(lr){8-12}
			& 
			& GRPO 
			& DAR 
			& AHR 
			& InfoNCE 
			& SACRL 
			& 1 km 
			& 25 km 
			& 200 km 
			& 750 km 
			& 2500 km \\
			\midrule
			Qwen-VL 
			& -- & -- & -- & -- & -- & -- 
			& 8.58 & 32.53 & 43.11 & 58.93 & 72.37 \\
			
			Qwen-VL + SFT 
			& $\checkmark$ & -- & -- & -- & -- & -- 
			& 13.55 & 36.67 & 54.95 & 72.71 & 83.55 \\
			
			Qwen-VL + SFT + DAR 
			& $\checkmark$ & $\checkmark$ & $\checkmark$ & -- & -- & -- 
			& 15.15 & 39.97 & 56.26 & 72.97 & 84.98 \\
			
			Qwen-VL + SFT + DAR + AHR 
			& $\checkmark$ & $\checkmark$ & $\checkmark$ & $\checkmark$ & -- & -- 
			& 15.48 & 40.21 & 56.32 & 73.26 & 84.66 \\
			
			Qwen-VL + SFT + DAR + AHR + InfoNCE 
			& $\checkmark$ & $\checkmark$ & $\checkmark$ & $\checkmark$ & $\checkmark$ & -- 
			& 15.22 & 38.91 & 54.32 & 71.64 & 84.22 \\
			
			GeoSACRL
			& $\checkmark$ & $\checkmark$ & $\checkmark$ & $\checkmark$ & $\checkmark$ & $\checkmark$ 
			& \textbf{16.85} & \textbf{40.71} & \textbf{56.36} & \textbf{73.74} & \textbf{85.29} \\
			\bottomrule
		\end{tabular}
	}
	
	\vspace{0.3em}
	
	\footnotesize
	\textit{Note:} DAR denotes Distance-Aware Reward, AHR denotes Administrative Hierarchy Reward, InfoNCE denotes the conventional InfoNCE contrastive loss, and CRL denotes the spatially-aware contrastive representation learning. The best results are shown in bold.
	
\end{table}

SFT provides a fundamental initialization for subsequent reinforcement learning optimization. The results of Qwen-VL+SFT show that compared with the original Qwen-VL baseline,  SFT consistently improves localization performance across all distance thresholds. This demonstrates that supervised geographic instruction tuning effectively enhances the model’s ability to associate visual patterns with structured geographic information, including administrative labels and coordinate representations. Moreover, learning a stable output format during SFT reduces invalid responses and provides a reliable starting point for subsequent GRPO optimization.

After introducing the distance-aware reward, the gelocation accuracy continues to improve  compared with the SFT baseline, particularly for fine-grained localization. This improvement verifies that continuous spatial feedback provides a more informative optimization signal than conventional sequence-level supervision. Unlike cross-entropy objectives that treat different incorrect predictions similarly, DAR explicitly considers the geographic deviation between predicted and ground-truth coordinates, allowing the model to distinguish between small local errors and large-scale geographic mistakes. Therefore, DAR effectively aligns the optimization objective with the continuous characteristics of geographic space.

The administrative hierarchy reward provides additional supervision by constraining the consistency among country, state/province, and city predictions. The results show that although the performance gain introduced by AHR is relatively smaller than DAR, it improves the model on most localization thresholds. This is expected because coordinate-level distance supervision already provides direct spatial guidance, while AHR mainly focuses on semantic consistency among hierarchical geographic entities. By combining DAR and AHR, GeoSACRL benefits from both continuous spatial optimization and coarse-to-fine geographic reasoning, leading to more consistent structured predictions.

We further investigate the influence of contrastive representation learning by comparing conventional InfoNCE with the proposed SACRL. The results show that directly applying standard InfoNCE does not provide consistent improvements and even decreases performance on several thresholds. This indicates that treating all negative samples equally is unsuitable for image geolocation. Unlike traditional classification tasks, geographic locations exhibit continuous spatial relationships: nearby regions often share similar visual characteristics, while distant locations should be more strongly separated. Uniformly pushing all negative samples away may therefore destroy meaningful geographic structures in the latent representation space. In contrast, GeoSACRL achieves consistent improvements by introducing spatially-aware supervision into contrastive optimization. By assigning adaptive weights according to Haversine distances, GeoSACRL preserves latent similarity among geographically close regions while enforcing stronger separation between distant locations. These results demonstrate that explicitly incorporating geographic topology into the representation space provides complementary benefits beyond output-level reward optimization.

The ablation results validate the effectiveness of each component in GeoSACRL. SFT provides geographic knowledge initialization, DAR introduces continuous spatial error supervision, AHR enhances hierarchical consistency, and SACRL aligns the latent representation space with the topology of geographic space. The combination of these components enables LVLMs to achieve more accurate and spatially consistent image geolocation.

\subsection{Qualitative Case Analysis}
\begin{figure}[!t]
	\centering
	\includegraphics[width=0.5\linewidth]{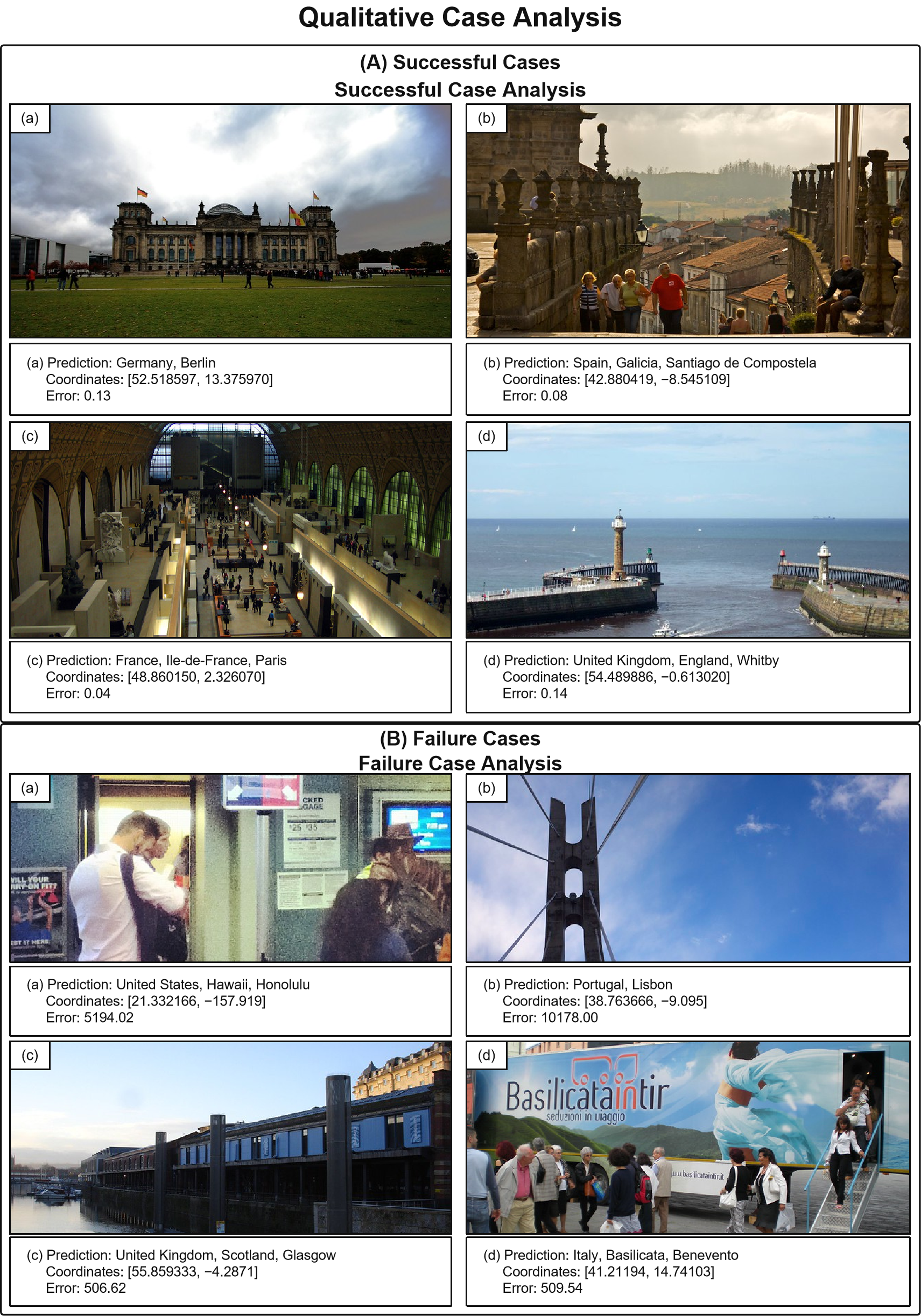}
	\caption{
		Qualitative analysis of GeoSACRL predictions. 
		(A) Successful cases where the model accurately localizes images by exploiting geographic cues such as landmarks, architectural styles, and environmental characteristics. 
		(B) Failure cases caused by visually similar environments, insufficient geographic evidence, or ambiguous scenes.
	}
	\label{fig:case_analysis}
\end{figure}

To further investigate the effectiveness of GeoSACRL in practical image geolocation scenarios, we present several qualitative examples of successful and failed predictions in Fig.~\ref{fig:case_analysis}. These examples provide an intuitive analysis of how the model utilizes visual geographic cues and reveal the remaining challenges in complex localization cases.

As shown in Fig.~\ref{fig:case_analysis}(A), GeoSACRL successfully identifies several representative locations with different visual characteristics, including urban landmarks, historical buildings, and coastal environments. For these cases, the model accurately predicts the corresponding countries and cities with very small localization errors. This indicates that the proposed framework can effectively capture discriminative geographic information from images, such as architectural styles, landmark structures, urban layouts, and environmental characteristics. In particular, the predicted coordinates are close to the ground-truth locations even when explicit textual clues are unavailable, demonstrating that the learned representations have acquired meaningful geographic semantics.

In contrast, Fig.~\ref{fig:case_analysis}(B) presents several failure cases. The errors mainly occur in visually ambiguous environments where different regions share similar geographic appearances. For example, indoor scenes, modern infrastructures, and transportation-related environments often lack distinctive regional cues, causing the model to confuse geographically distant locations. In addition, some failures arise from the visual similarity between regions with comparable architecture, climate, or urban landscapes. These results suggest that although GeoSACRL effectively aligns LVLM representations with geographic topology, the model still faces challenges when images contain insufficient or ambiguous geographic evidence.

\subsection{Geographic Representation Analysis}
\label{sec:representation_analysis}

To investigate whether GeoSACRL improves the geographic structure of
LVLM representations beyond final localization accuracy, we conduct a
representation-level analysis on all 12,000 samples from
MP16-Reason-Test. We compare four training stages, including the original Qwen2.5-VL-7B, SFT initialization, GRPO optimization, and the complete GeoSACRL model. For each image, the model generates a structured geolocation response using the same inference prompt. We extract the last-layer hidden states corresponding to the generated completion tokens and apply mean pooling followed by $\ell_2$ normalization to obtain the response-conditioned representation $\mathbf{z}_i$.

The geographic alignment of learned representations is evaluated by
measuring the consistency between representation space distance and
real-world geographic distance. Specifically, we compute cosine
distances between representation pairs and Haversine distances between their corresponding ground-truth coordinates. Spearman~\cite{spearman2010proof} rank correlation $\rho$ is calculated over 200,000 randomly sampled image pairs. A higher correlation indicates that the learned representation geometry better
preserves the continuous structure of geographic space.

\begin{figure}[!t]
	\centering
	\includegraphics[
	width=0.5\linewidth
	]{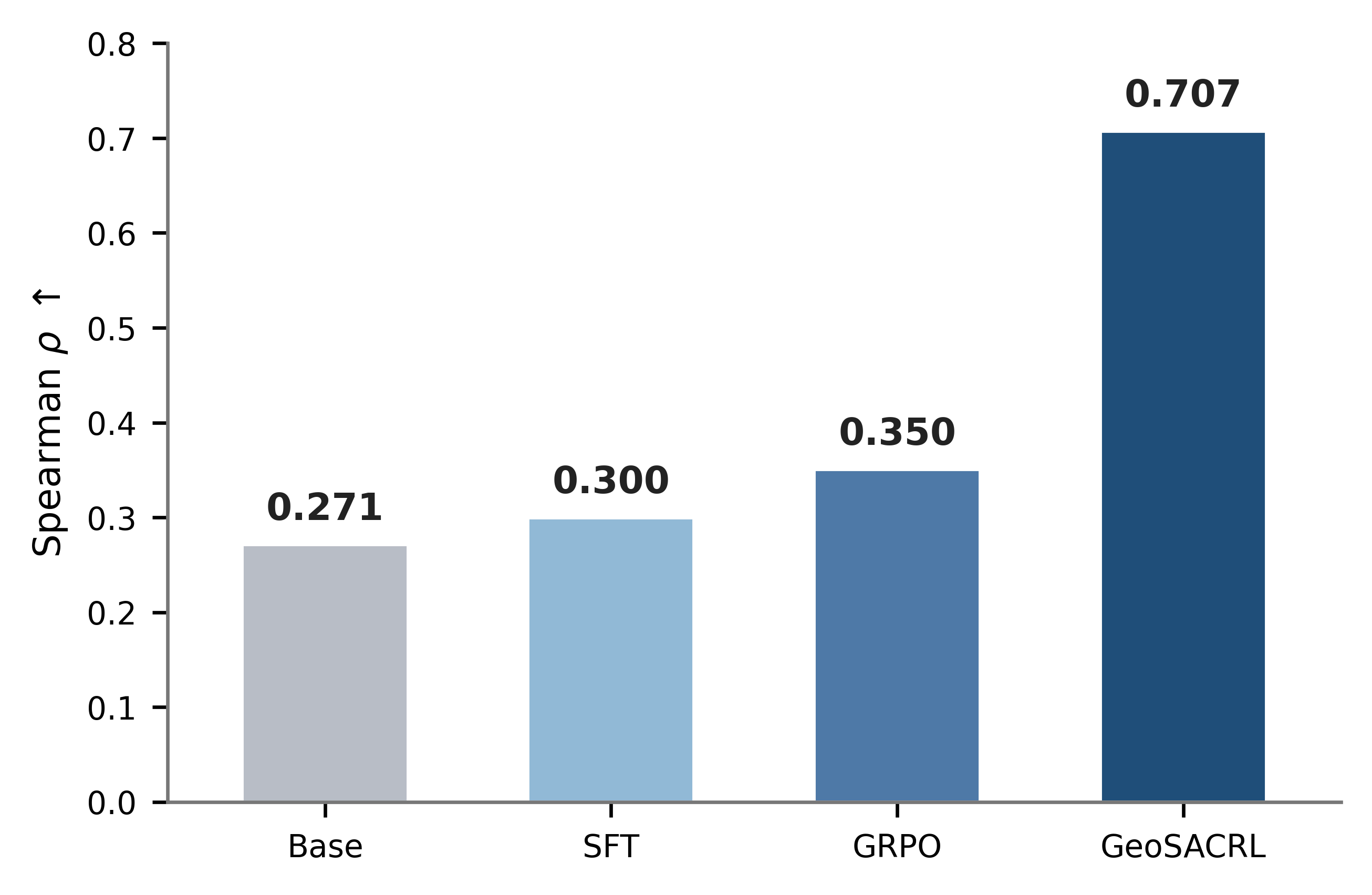}
	\caption{
		Spearman correlation between representation distance and ground-truth
		geographic distance on MP16-Reason-Test. The correlation is computed
		over 200,000 image pairs using response-conditioned representations in
		the original high-dimensional space. Higher values indicate that the
		learned representations better preserve real-world geographic distance
		relationships.
	}
	\label{fig:representation_metrics}
\end{figure}

As shown in Fig.~\ref{fig:representation_metrics}, the original Qwen2.5-VL-7B achieves a Spearman correlation of 0.271, while SFT and GRPO further improve the correlation to 0.300 and 0.350, respectively, showing that geographic instruction tuning and reward optimization provide limited improvements to the latent representation structure. In contrast, GeoSACRL achieves a substantially higher correlation of 0.707. This result demonstrates that the proposed spatially-aware contrastive representation learning module effectively aligns LVLM representations with geographic topology. By introducing geographically distance‑aware contrastive constraints, \allowbreak Geo\-SACRL encourages representations of nearby locations to stay close and enlarges the separation for distant regions. Accordingly, the gains brought by GeoSACRL manifest not only in localization accuracy but also in the intrinsic geographic structure of LVLM representations.

\FloatBarrier
\section{Conclusions}
This work investigated LVLM-based image geolocation from the perspective of spatially structured representation learning rather than solely optimizing output predictions. GeoSACRL jointly aligns response-conditioned
representations with geographic structures while optimizing hierarchical localization outputs through reinforcement learning. Experiments demonstrate that GeoSACRL achieves competitive retrieval-free performance on multiple benchmarks, with particularly strong improvements in fine-grained localization. Moreover, the increase of Spearman correlation between representation distance and geographic distance from 0.350 after GRPO optimization to 0.707 with GeoSACRL indicates that the proposed method improves not only prediction accuracy but also the geographic consistency of the learned latent space. These results highlight the potential of structured supervision for multimodal recognition tasks with continuous and metric label spaces.

Nevertheless, several limitations remain. First, performance gains are not uniform across all geographic distributions, and visually ambiguous or long-tailed regions remain challenging. Second, the current evaluation mainly focuses on Qwen2.5-VL-7B, and further investigation across diverse LVLM architectures is required. Third, the learned representations are extracted from generated responses and may still contain lexical information from place names and coordinates, making it difficult to completely isolate visual geographic knowledge.

Future work will explore adaptive multi-scale geographic supervision, geographically informed hard-negative sampling, and uncertainty-aware localization. Extending evaluation to more LVLM backbones, unseen geographic
domains, and controlled distribution shifts will further assess the generalization capability of the framework. Beyond image geolocation, the proposed distance-aware soft supervision strategy may also benefit other
pattern recognition tasks with continuous, metric, or hierarchical label structures.

\section*{CRediT authorship contribution statement}
Chun Liu: Investigation, Formal analysis. Hao Wei: Conceptualization, Methodology, Investigation, Writing‑original draft. Zhenxiang Huo: Investigation, Validation. Gaoshuang Huang: Methodology, Writing‑review \& editing, Project administration. Linlin Zhu: Supervision, Funding acquisition. Tao Xu: Supervision, Funding acquisition. Jie Ma: Data curation, Visualization.
\section*{Declaration of Competing Interest}
The authors declare that they have no known competing financial interests or personal relationships that could have appeared to influence the work reported in this paper.
\section*{Data availability}
Data will be made available on request.

\section*{Acknowledgments}
This work is partially supported by National Key Laboratory of Space Datum Fund Project under grant No. SKLSD2025-ZZ-14, National Key Laboratory of Integrated Aircraft Control Technology Fund Project under grant No. WDZC2024601B02, Major Science and Technology Projects of Henan Province under grant No. 251100240100, and Key Project of Geographic Science and Engineering Department of Henan University under grant No. DLXKKY250308.

\bibliographystyle{elsarticle-num}
\bibliography{reference}

\end{document}